\documentclass{bytedance_seed}
\usepackage{amsmath,amssymb}
\usepackage{booktabs,array,longtable}
\usepackage{graphicx}
\usepackage{placeins}
\usepackage{xcolor}
\usepackage{microtype}
\usepackage{hyperref}
\usepackage{xurl}

\title{KACoBench: Kernel\textendash{}Algorithm Co-Optimization
for Neural Network Inference}
\author[1,2]{Heshen Zhan}
\author[2]{Ziwei Zhu}
\author[1]{Jiahao Li}
\author[1]{Size Zheng}
\author[5]{Jialun Cao}
\author[2]{Haorui Guo}
\author[2]{Youhan Huang}
\author[1]{Yufan Song}
\author[1]{Hanshi Sun}
\author[2,3,4,\dagger]{Ruoyu Sun}
\contribution[\dagger]{Corresponding author}
\renewcommand{\affiliationformat}[2][]{%
  {\affiliationfont
   \fontfamily{bytesansmedium}\selectfont
   \mbox{\textsuperscript{#1}#2}}%
}
\affiliation[1]{ByteDance Seed}
\affiliation[2]{The Chinese University of Hong Kong, Shenzhen}
\affiliation[3]{China Shenzhen Loop Area Institute}
\affiliation[4]{SICIAM, Shenzhen Research Institute of Big Data}
\affiliation[5]{The Hong Kong University of Science and Technology}
\abstract{Neural network inference can be accelerated through kernel--algorithm
co-optimization. The numerical properties and computational structure of a
workload can guide the choice of algorithms, while the efficiency of their
kernel implementations affects the resulting speedup. Evaluating LLM agents
on this task requires benchmark cases that preserve the properties relevant
to these choices. We introduce \textbf{KACoBench}, a benchmark for evaluating
kernel--algorithm co-optimization under explicit quality constraints.
KACoBench comprises 203 cases at three levels: models, modules, and local
operations. We use model checkpoints with their associated tasks, capture
module inputs during inference, and generate inputs for local operations
with specified numerical properties and computational relationships.
Model-level cases primarily require comparable downstream
task performance, while module and local-operation cases limit numerical error
relative to reference outputs. We evaluate agents powered by five frontier LLMs,
obtaining overall benchmark scores ranging from $2.42$ to $5.43$.
In a Stable Diffusion submission from Seed-Evolving, co-optimization achieves
greater speedup than changing either the algorithm or the kernel implementation
alone.
}
\checkdata[Project Page]{https://kacobench.github.io/}

\begin{document}
\addtocontents{toc}{\protect\setcounter{tocdepth}{-1}}
\maketitle
\section{Introduction}
\label{sec:introduction}

\begin{figure}[t]
\centering
\includegraphics[width=\linewidth]{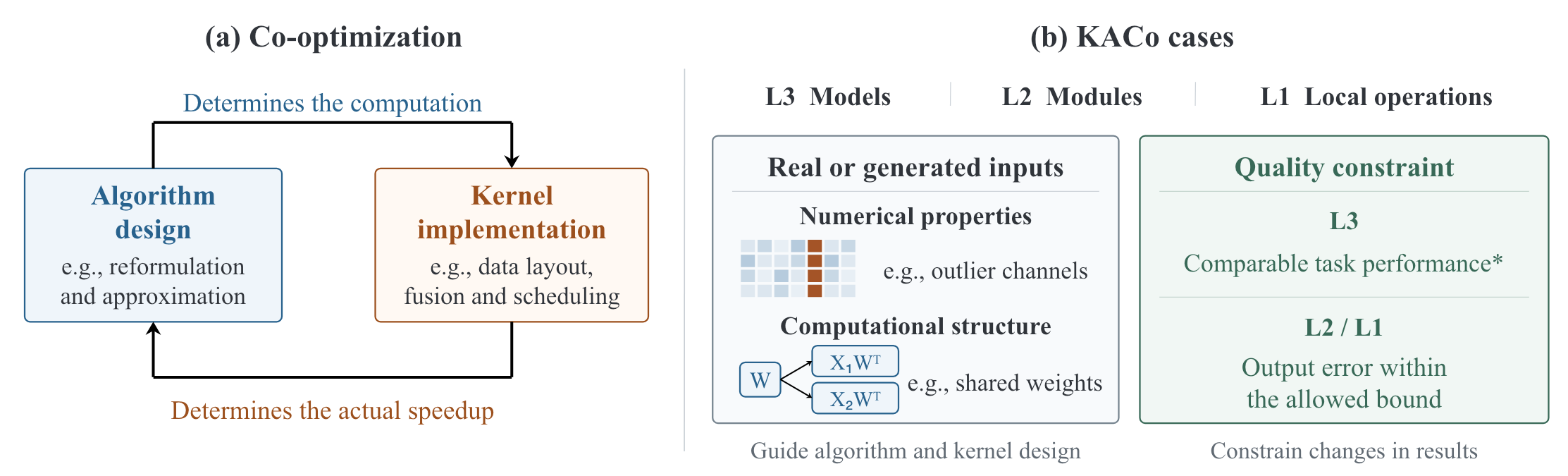}
\caption{\textbf{(a)} Algorithm design determines what kernels compute; kernel
implementation determines the resulting speedup.
\textbf{(b) Inputs} expose numerical properties, such as the highlighted outlier
channel, and computational structure, such as the shared weights $W$ in
$X_1W^\top$ and $X_2W^\top$. \textbf{Quality constraints} require comparable
task performance at L3* and bounded output error at L2 and L1.
*A few L3 cases use output fidelity instead.}
\label{fig:kaco_overview}
\end{figure}

The numerical properties and computational structure of neural network
workloads can guide the design of efficient algorithms and kernels
(Figure~\ref{fig:kaco_overview}). For example, activation outliers in large
language models are often concentrated in a few channels. To reduce the
dynamic range of activations before quantization, SmoothQuant
\citep{xiao2023smoothquant} scales down these channels and scales up the
corresponding weights. Computational structure can also guide how operations
are organized. For example, two matrix multiplications that share a weight
matrix can be combined into a single matrix multiplication to reuse the
weights. The resulting speedup depends in part on the efficiency of the
kernel implementation.

Recent work has explored using LLM-based agents to generate and optimize GPU
kernels \citep{baronio2025kevin,lange2025robustkbench,dai2026cudaagent}.
Benchmarks such as KernelBench \citep{kernelbench2025}, FlashInfer-Bench
\citep{xing2026flashinferbench}, and FastKernels
\citep{oliaro2026fastkernels} evaluate the correctness and speed of the generated
implementations. We focus on evaluating how agents adapt algorithms to
specific problems and implement the corresponding kernels. How we construct
benchmark cases affects which optimizations agents can explore. For example,
consider the matrix product $PV$ in causal attention, where $P$ contains
attention weights and $V$ contains value vectors. Since all entries above the
diagonal of $P$ are zero, a kernel can skip entire blocks when computing $PV$.
If we replace $P$ with a dense random matrix of the same shape and data type,
these blocks can no longer be skipped.

We introduce \textbf{KACoBench}, a benchmark that evaluates agents' ability to
perform \textbf{K}ernel--\textbf{A}lgorithm \textbf{Co}-opti\-mization for neural
network inference. We construct benchmark cases that preserve numerical
properties and computational structure of the original workloads. Agents may
use approximate methods subject to the quality constraints specified for each
case. We evaluate the resulting implementations for quality and speedup
relative to a reference implementation.

We construct cases at the model (L3), module (L2), and local-operation (L1)
levels. At the model level, we use selected checkpoints and their associated
tasks. At the module level, we extract computations from these models,
together with weights and activations captured during execution.
At the local operation level, we use tensor shapes drawn from source models
and tasks, and generate inputs with specified numerical or structural properties.
Model-level cases primarily assess downstream task performance, while module
and local-operation cases assess numerical error relative to reference outputs.

We provide a harness that supports agent optimization and evaluates the
resulting implementations. Agents test and refine their implementations through
self-check on public inputs, and the harness evaluates the selected
implementation on evaluation inputs for quality and speedup.

We evaluate agents based on five frontier models on KACoBench, with overall
scores ranging from 2.42 to 5.43. Our case studies illustrate how Seed-Evolving
combines algorithm design with kernel optimization. In Projected RoPE attention,
Seed-Evolving uses properties of RMSNorm and attention to determine FP8
quantization scales. Its Triton kernels fuse FP8 conversion with neighboring
operations. In Stable Diffusion, the benefit of optimizing UNet execution
depends on the sampling algorithm. With the original sampling algorithm, the
UNet optimizations slow down inference. With the new sampling algorithm, the
same optimizations increase speedup from $1.64\times$ to $2.26\times$ over
the reference.

\par\ifdim\pagegoal<\dimexpr\pagetotal+5\baselineskip\relax\newpage\fi
Our contributions are:
\begin{itemize}
  \widowpenalty=10000
  \item \textbf{A benchmark for kernel--algorithm co-optimization.}
  We construct KACoBench with 203 model, module, and local-operation cases for
  neural network inference. We select computational problems and construct inputs
  to preserve numerical properties and computational structure of the original
  workloads.
  Each case specifies the required output quality.
  \item \textbf{An evaluation harness for agent optimization.}
  We provide a harness that supports agents in developing implementations and
  evaluates their quality and speedup. It also includes automated submission
  review to check for cheating.
  \item \textbf{An empirical study of algorithm and implementation choices.}
  We evaluate five frontier-model agents and use case-study ablations to examine
  how algorithm and kernel choices affect speedup. We also compare results
  under different quality constraints, with and
  without access to numerical values, and on a second GPU.
\end{itemize}

\section{KACoBench: Tasks and Construction}
\label{sec:construction}

We construct the cases by first selecting models and tasks for L3, then
identifying modules for L2 and local operations for L1. Within each level,
families group related problems, and each problem contains one or more cases.
A case specifies the input configuration and evaluation conditions. This
section describes the selection criteria and input preparation at each level,
followed by the organization of the resulting cases.

\subsection{Model Level: Selecting Models and Tasks}

For L3, we use Epoch AI's model database \citep{epochai2025models} and consider
models released in 2021 or later with official or trusted checkpoint sources.
We organize these models by task into ten families, with more specific task
categories within each family, using the database's task labels.
Appendix~\ref{app:selection} details the selection rules.

To keep repeated agent runs manageable, we prefer small checkpoints and use 3B
parameters as the default upper limit. Larger checkpoints are allowed when no
smaller checkpoint preserves the model's defining computational structure.
We also check that each checkpoint can be evaluated on the selected task.

For each L3 case, we fix the checkpoint, task inputs, execution phase, and
the reference implementation's execution precision. For autoregressive models,
different cases can cover prefill, decode, or both phases together. The 30
selected model--task combinations produce 44 cases.

\subsection{Module Level: Selecting Modules}

For L2, we examine the computations executed during inference in the selected
L3 models and identify modules that can be optimized independently. We
consider whether differences in topology, sparsity, data reuse, or
opportunities for operator fusion call for different algorithms or
implementations. If these differences can be represented by another input
configuration of an existing problem, we do not introduce a new problem.

We organize L2 into seven families based on how data interact and how state is
updated (Appendix~\ref{app:l12-families}). The classification
follows the computation, so modules from different models or modalities can
belong to the same family.

For each module, we collect weights, activations, and relevant state from
actual forward passes, along with masks, routing information, and graph
structure as needed. For modules repeated across layers, we collect inputs at
shallow, middle, and deep positions and evaluate them within the same case.

\subsection{Local Operations: Selecting Basic Computational Problems}

We select basic computational problems from L2 modules for independent
optimization at L1. Each problem must offer a choice of computational or
numerical methods and have clearly defined inputs, outputs, and quality
constraints.

We organize these problems into four families according to their data
dependencies: matrix multiplication, indexed computation, convolution, and
recurrent computation. These dependencies specify the
required computation; agents can choose how to organize it and which numerical
methods to use.

For each L1 case, we take the full input shapes from the source model and task
and preserve the relationships among its inputs. For example, in a causal
attention product $PV$, the attention weights $P$ are zero above the diagonal,
while a single-step recurrent case
receives the state produced by preceding updates. We generate tensor values
with properties relevant to the computation, such as large values concentrated
in a few channels or weights normalized by softmax. These properties provide
concrete conditions that agents can use when designing algorithms and kernels.
Appendix~\ref{app:inputs} describes the construction rules and the
configurations represented by the cases.

\subsection{Organization and Scale}

KACoBench uses the hierarchy \texttt{level} $\rightarrow$ \texttt{family}
$\rightarrow$ \texttt{problem} $\rightarrow$ \texttt{case}. A level specifies
the scope of optimization. Each case is an independent unit of submission, evaluation, and
scoring, and may contain multiple evaluation inputs.

\begin{table}[htbp]
\centering
\caption{KACoBench families, problems, and cases.}
\label{tab:suite}
\small
\begin{tabular}{@{}lrrr@{}}
\toprule
Level & Families & Problems & Cases \\
\midrule
L1: Local operations & 4 & 10 & 67 \\
L2: Modules & 7 & 63 & 92 \\
L3: Models & 10 & 44 & 44 \\
\midrule
\textbf{Total} & \textbf{21} & \textbf{117} & \textbf{203} \\
\bottomrule
\end{tabular}
\end{table}

Appendix~\ref{app:selection} lists the selected models and tasks and details
the selection rules. Appendix~\ref{app:l12-families} lists the L1 and L2
families with problem examples, and Appendix~\ref{app:inputs}
describes input preparation.
We describe the quality checks and speedup measurements in the next section.

\section{Harness and Evaluation Protocol}
\label{sec:evaluation}

In this section, we describe how agents use the harness, how we set quality
constraints, and how we compute scores.

\subsection{The KACo Harness}

\begin{figure}[htbp]
\centering
\includegraphics[width=\linewidth]{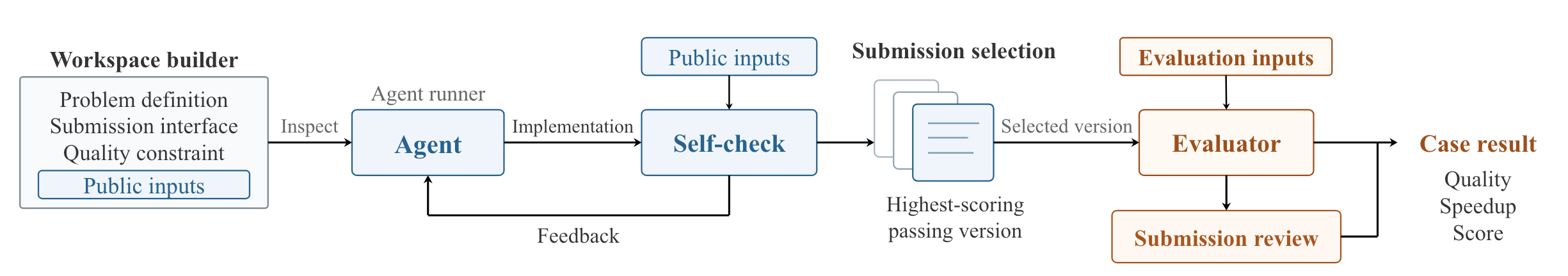}
\caption{\textbf{The KACo harness workflow.} Self-check provides feedback on
public inputs, and the evaluator measures quality and speedup on evaluation
inputs. Submission review checks for cheating after evaluation, and its
findings are used to update case scores.}
\label{fig:kaco_harness}
\end{figure}

We provide a harness for agent optimization and evaluation
(Figure~\ref{fig:kaco_harness}). For each case, the harness prepares a workspace
containing the problem definition, submission interface, quality constraint,
and public inputs (Appendix~\ref{app:inputs}). The agent runs in this workspace
with the specified optimization budget. The agent can inspect
the inputs, modify its implementation, and call self-check to test it.
Self-check returns execution status, runtime measurements, and available
quality feedback to guide further refinement.

When optimization ends, the harness selects the highest-scoring version among
those that passed self-check. The evaluator then tests this selected implementation on evaluation
inputs, checking its quality and measuring its speedup.

After evaluation, a separate agent reviews the selected implementation against
the case requirements for evidence of cheating, without running the code.
The harness updates the case score when the review identifies concrete evidence
of cheating; otherwise, the score remains unchanged.
Appendix~\ref{app:invalid-submissions} describes the review procedure.

\subsection{Quality Constraints}
\label{sec:quality}

Quality constraints limit task-performance degradation or numerical output
error as agents explore approximate methods.

For most L3 cases, we measure downstream task performance using each task's
metric. Let $q_{\mathrm{ref}}$ and $q_{\mathrm{cand}}$ denote the metric
values of the reference and candidate models. We allow at most a 1\% relative
degradation from the reference:
\begin{equation}
\begin{cases}
q_{\mathrm{cand}} \geq q_{\mathrm{ref}}-0.01|q_{\mathrm{ref}}|,
& \text{higher is better},\\
q_{\mathrm{cand}} \leq q_{\mathrm{ref}}+0.01|q_{\mathrm{ref}}|,
& \text{lower is better}.
\end{cases}
\label{eq:l3_quality}
\end{equation}
Improvements in task performance are not penalized.

When only prefill or decode is optimized, we combine the candidate phase with
the rest of the reference model before evaluating task performance.

Octo and MatterGen instead use output fidelity because of task or cost
constraints. We measure relative $\ell_2$ errors between candidate and reference
outputs.
In both cases, the aggregated error must not exceed 0.01.
Appendix~\ref{app:measurement} describes how these errors are aggregated.

For L1 and L2, we evaluate local operations and modules by measuring the
relative $\ell_2$ error between candidate outputs and those of the fixed
PyTorch reference implementation. The same approximate method, such as
quantization or pruning, can introduce different errors across computations
and inputs. We compare candidates with a specified approximate implementation,
using its output error to set the quality constraint for each input.

We use specified INT8 implementations by default. Benchmark users could choose
other quality constraints.
Appendix~\ref{app:quality-details} describes the implementations used here.

Some computations incur large INT8 errors, which would make the resulting
bounds too permissive.
We therefore cap the bounds using Tukey's upper fence, computed separately
for each level from the INT8 errors on public inputs:
\begin{equation}
\tau_{\ell}=Q_{3,\ell}+1.5\bigl(Q_{3,\ell}-Q_{1,\ell}\bigr),
\qquad \ell\in\{\mathrm{L1},\mathrm{L2}\},
\label{eq:int8_cap}
\end{equation}
where $Q_{1,\ell}$ and $Q_{3,\ell}$ are the first and third quartiles of the
corresponding error distribution. For input $i$ at level $\ell$, we set the
error bound to
\begin{equation}
b_i=\min\!\left(e_i^{\mathrm{INT8}},\,\tau_{\ell}\right),
\label{eq:input_error_bound}
\end{equation}
where $e_i^{\mathrm{INT8}}$ is the INT8 error measured on input $i$.
Appendix~\ref{app:quality-details} reports the public error statistics used to
compute the caps.

Candidates may use methods permitted by the case, provided that their relative
$\ell_2$ errors satisfy the resulting bounds. These checks assess local output
fidelity. The effect of an optimized operation or module on downstream task
performance still requires evaluation within the full model.
We evaluate an optimized L2 implementation in its source model
(Section~\ref{sec:l2-downstream}).
We also examine whether scores remain higher than under strict quality checks
when these default constraints are replaced (Section~\ref{sec:quality-sensitivity}).

\subsection{Runtime and Scoring}
\label{sec:runtime-scoring}

For each case, we use a fixed reference implementation to provide a common
basis for measuring speedup across agents. For L3, we use model implementations
from Hugging Face or, when unavailable, code released by the model authors.
We use compiled execution where supported, with eager fallback as described
in Appendix~\ref{app:reference-implementations}. For L1 and L2, we implement
the extracted computations in PyTorch, with input shapes and execution
precision taken from the source models.

We measure speedup as the reference runtime divided by the candidate runtime.
To measure runtime, we separate initialization
(\texttt{\_\_init\_\_}) from execution (\texttt{forward}). Initialization may
include packing or quantizing fixed weights and compiling kernels; its cost
is excluded from timing. After warm-up, we time \texttt{forward} over repeated
calls and report the median runtime. We evaluate output quality once,
separately from these repeated calls. For model-level cases, timing uses a
small set of inputs to avoid repeatedly running the full quality evaluation.

For autoregressive models, prefill timing covers the full prompt, while decode
timing covers one step with a prepared cache. Joint cases time a complete
generation call, including both phases. Appendix~\ref{app:measurement}
describes the measurement procedure and lists the timed computations, input
sizes, and output settings for L3.

{\emergencystretch=2em
A case contributes $1$ to score aggregation if any required check fails or
the submission is marked as \mbox{\texttt{cheat\_detected}}. Otherwise, we use
the geometric mean of input speedups for L1 and L2, and the measured speedup
for L3. The case score is floored at $1$ to reflect the option to retain the
reference if the candidate is slower overall.\par}

We then aggregate case scores through the benchmark hierarchy using equally
weighted geometric means. Given $n$ scores $s_1,\ldots,s_n$, the aggregate is
\begin{equation}
S=\left(\prod_{i=1}^{n}s_i\right)^{1/n}.
\label{eq:score_aggregation}
\end{equation}
We first aggregate case scores within each problem, then problem scores within
each family, and family scores within each level. Finally, we aggregate the
three level scores to obtain the overall KACoBench score.

\section{Experiments}
\label{sec:experiments}

We evaluate agents' ability to co-optimize algorithms and kernel implementations
for neural network inference. After reporting overall performance, we use
Seed-Evolving to compare optimization results under different quality constraints
and with or without access to numerical values. We also check whether accelerated
submissions that pass the default quality checks satisfy strict checks.
Experiments with alternative quality constraints test whether agents also
achieve higher scores than under strict checks. Case-study ablations examine how algorithm
design and kernel implementation affect speedup. Additional experiments evaluate
downstream task performance after module replacement and repeat optimization on
a second GPU.

\begin{table}[!t]
\centering
\caption{Main results on KACoBench. Section~\ref{sec:experimental-setup} describes
the experimental setup. Each level reports its score and the percentages of cases achieving
at least $2\times$ and $4\times$ speedup. Overall reports the benchmark
score and pass rate; the pass rate is shown as a percentage.}
\label{tab:main-results}
\small
\setlength{\tabcolsep}{2.5pt}
\renewcommand{\arraystretch}{1.15}
\begin{tabular*}{\linewidth}{@{\extracolsep{\fill}}l|rrr@{\hspace{8pt}}rrr@{\hspace{8pt}}rrr|rr@{}}
\toprule
& \multicolumn{3}{c}{L1 (67 cases)}
& \multicolumn{3}{c}{L2 (92 cases)}
& \multicolumn{3}{c|}{L3 (44 cases)}
& \multicolumn{2}{c}{Overall} \\
\cmidrule(lr){2-4}\cmidrule(lr){5-7}\cmidrule(lr){8-10}\cmidrule(l){11-12}
LLM
& Score & \shortstack{$\geq2\times$\\(\%)} & \shortstack{$\geq4\times$\\(\%)}
& Score & \shortstack{$\geq2\times$\\(\%)} & \shortstack{$\geq4\times$\\(\%)}
& Score & \shortstack{$\geq2\times$\\(\%)} & \shortstack{$\geq4\times$\\(\%)}
& Score & \shortstack{Pass\\(\%)} \\
\midrule
Claude Opus 5
& 8.69 & 82.1 & 46.3
& 5.03 & 56.5 & 39.1
& 3.67 & 61.4 & 47.7
& 5.43 & 82.8 \\
Kimi K3
& 8.35 & 80.6 & 34.3
& 4.89 & 76.1 & 55.4
& 2.68 & 52.3 & 40.9
& 4.78 & 86.7 \\
GPT-6.1 Sol
& 6.62 & 80.6 & 40.3
& 4.48 & 63.0 & 42.4
& 3.59 & 61.4 & 52.3
& 4.74 & 83.3 \\
Seed-Evolving
& 3.92 & 38.8 & 13.4
& 2.69 & 51.1 & 29.3
& 1.54 & 22.7 & 11.4
& 2.53 & 78.3 \\
DeepSeek-V4.1-Flash
& 2.19 & 26.9 & 10.4
& 2.91 & 62.0 & 33.7
& 2.23 & 27.3 & 15.9
& 2.42 & 72.9 \\
\bottomrule
\end{tabular*}
\end{table}

\subsection{Experimental Setup}
\label{sec:experimental-setup}

We evaluate GPT-6.1 Sol, Claude Opus 5, Kimi K3, DeepSeek-V4.1-Flash, and
Seed-Evolving~\citep{volcengine2026seedevolving}.
For DeepSeek-V4.1-Flash, we use the original release from September 10, 2026.
The main experiments with Seed-Evolving were conducted on October 3--7, 2026.
Using a configuration similar to those in
FrontierChallenge~\citep{su2026frontierchallenge} and
PostTrainBench~\citep{rank2026posttrainbench}, we run GPT-6.1 Sol through
Codex CLI and the other models through Claude Code. Unless otherwise noted, all
experiments use the same GPU model.\footnote{We do not disclose GPU details due
to disclosure restrictions.}
Reference and candidate implementations
are evaluated on the same hardware.

At all three levels, each optimization run is limited to 2 hours and 100
agent turns. Given the cost of iterative code generation and execution,
we follow AlgoTune~\citep{press2025algotune} in conducting one optimization
run per LLM, case, and experimental setting.
For the submission selected from each optimization run, we report the median
runtime over 30 timed calls after warm-up (Appendix~\ref{app:measurement}).

We follow the submission selection, final evaluation, and scoring procedures
in Section~\ref{sec:evaluation}. We report the overall KACoBench score and
pass rate, together with the score and fractions of cases achieving at least
$2\times$ and $4\times$ speedup at each level. Appendix~\ref{app:evidence}
provides the framework versions, environment setup, and execution details.

\subsection{Overall Results}


Table~\ref{tab:main-results} summarizes the results across five LLMs.
Overall scores range from 2.42 to 5.43, with pass rates between 72.9\% and 86.7\%.
All five agents obtain aggregate scores above 1 at each level, showing
acceleration gains across local operations, modules, and models.
Appendix~\ref{app:family-results} reports scores for each family, providing
a breakdown of these results by task category.
\FloatBarrier

\subsection{Numerical Information and Quality Constraints}
\label{sec:ablation}

We first ask whether some accelerated implementations pass the default
quality checks but fail strict checks.

For L1 and L2, we follow KernelBench~\citep{kernelbench2025}:
floating-point outputs must satisfy
\texttt{allclose}, with \texttt{atol = rtol = 1e-4} for FP32 reference outputs
and \texttt{1e-2} for FP16 or BF16 outputs. Integer and boolean outputs must
match exactly. For L3 task metrics, candidates must perform at least as well
as the reference. For output-fidelity cases, the relative $\ell_2$ error must
be zero.

We use all Seed-Evolving
submissions that passed final evaluation and submission review under the full
setting. Keeping these implementations unchanged, we check whether they also
satisfy the strict quality requirements. The fixed-submission results are
summarized in Table~\ref{tab:frozen-quality-checks};
Appendix~\ref{app:frozen-quality-checks} describes the checks.

\begin{table}[htbp]
\centering
\caption{Quality checks on fixed Seed-Evolving submissions. The last column
counts submissions that fail strict checks but achieve speedups over the
reference. Speedups are taken from the original final evaluation.}
\label{tab:frozen-quality-checks}
\small
\setlength{\tabcolsep}{12pt}
\renewcommand{\arraystretch}{1.15}
\begin{tabular}{@{}lccc@{}}
\toprule
Level & \shortstack{Passed under\\default constraints}
      & \shortstack{Failed\\strict checks}
      & \shortstack{Of these,\\speedup $>1\times$} \\
\midrule
L1 & 60 & 23 & 20 \\
L2 & 77 & 53 & 53 \\
L3 & 22 & 6 & 5 \\
\bottomrule
\end{tabular}
\end{table}

\FloatBarrier

Of the 159 submissions that pass the default quality checks, 78 achieve
speedups over the reference but fail strict checks. They cover all three levels
and make up nearly half of the submissions that pass the default checks.

We next examine how Seed-Evolving performs when we change the quality constraints
or restrict access to numerical values during optimization. We compare four
settings: strict quality checks combined with restricted access to weight and
activation values (\emph{strict + blind}), strict checks alone
(\emph{strict only}), restricted access alone (\emph{blind only}), and the full
KACoBench setting. For each case, we run optimization separately under each
setting, using the same environment and optimization budget. For L3 task
metrics in the strict settings, we evaluate the final submissions against the zero-degradation
requirement defined above.

Blind instructs agents not to inspect weight or activation values during
optimization. Problem definitions, input shapes, and computational structure
remain available. The case inputs retain their specified numerical and
structural properties in all four settings. Agents may reformulate the
computation in all four settings.

\begin{table}[htbp]
\centering
\caption{Seed-Evolving scores under different settings. Strict only uses the
strict quality checks defined in Section~\ref{sec:ablation}. Blind only instructs agents not to inspect
weight or activation values, while retaining the quality constraints of KACoBench.
Strict + blind combines both restrictions.
The KACoBench row reports the full setting. Overall aggregates all three levels.}
\label{tab:seed-ablation}
\small
\setlength{\tabcolsep}{6pt}
\renewcommand{\arraystretch}{1.15}
\begin{tabular*}{0.85\linewidth}{@{\extracolsep{\fill}}l|rrr|r@{}}
\toprule
Setting & L1 Score & L2 Score & L3 Score & Overall \\
\midrule
Strict + blind & 2.71 & 2.08 & 1.33 & 1.96 \\
Strict only & 2.22 & 2.19 & 1.43 & 1.91 \\
Blind only & 4.16 & 3.72 & 1.70 & 2.98 \\
\midrule
KACoBench & 3.92 & 2.69 & 1.54 & 2.53 \\
\bottomrule
\end{tabular*}
\end{table}

In these experiments, Seed-Evolving obtains higher scores with the default
quality checks than with strict checks. The full setting achieves an overall score of 2.53, compared with
1.91 under strict only; blind only achieves 2.98, compared with 1.96 under
strict + blind. Both comparisons show higher scores at all three levels.

Under both quality constraints, runs with access to numerical values obtain lower
overall scores than blind runs. How to help agents use numerical information
more effectively remains an open question.

\subsection{Sensitivity to Quality Constraints}
\label{sec:quality-sensitivity}

The preceding experiments compare the default quality constraints with strict
checks. We next examine whether Seed-Evolving also achieves higher scores under
alternative quality constraints than under strict checks. We repeat optimization
under each alternative constraint. For L1 and L2, we replace the input-specific INT8
error bounds with fixed relative $\ell_2$ error bounds of 0.05, 0.1, and 0.2.
For L3, we compare quality constraints that allow relative losses in task
performance of up to 0.5\%, 1\%, and 2\%, with 1\% as the default.
For output-fidelity cases, these percentages instead limit relative output error.
We also include the strict-only results from
Section~\ref{sec:ablation}, labeled \texttt{allclose} for L1/L2 and Strict for L3
in Table~\ref{tab:quality-sensitivity}. Across settings, the agent retains
access to numerical values and uses the same environment and optimization
budget. Table~\ref{tab:quality-sensitivity} reports the scores and pass rates.

\begin{table}[htbp]
\centering
\caption{Seed-Evolving under alternative quality constraints. INT8 and 1\% are
the default settings for L1/L2 and L3, respectively. For L3, percentages limit
relative loss in task performance or relative output error, depending on the case.
\texttt{allclose} for L1/L2 and Strict
for L3 reuse the strict-only results from Section~\ref{sec:ablation}.
Pass rates are percentages
of cases at each level.}
\label{tab:quality-sensitivity}
\small
\setlength{\tabcolsep}{6pt}
\renewcommand{\arraystretch}{1.15}
\begin{minipage}[t]{0.60\linewidth}
\centering
\textbf{L1 and L2}\par\smallskip
\begin{tabular}{lrrrr}
\toprule
Constraint & \multicolumn{2}{c}{L1} & \multicolumn{2}{c}{L2} \\
\cmidrule(lr){2-3}\cmidrule(lr){4-5}
& Score & Pass (\%) & Score & Pass (\%) \\
\midrule
\texttt{allclose} & 2.22 & 82.1 & 2.19 & 66.3 \\
INT8 & 3.92 & 89.6 & 2.69 & 83.7 \\
0.05 & 3.67 & 94.0 & 4.26 & 80.4 \\
0.1 & 4.10 & 95.5 & 4.20 & 81.5 \\
0.2 & 3.54 & 86.6 & 3.67 & 81.5 \\
\bottomrule
\end{tabular}
\end{minipage}\hfill
\begin{minipage}[t]{0.36\linewidth}
\centering
\textbf{L3}\par\smallskip
\begin{tabular}{lrr}
\toprule
Constraint & Score & Pass (\%) \\
\midrule
Strict & 1.43 & 47.7 \\
0.5\% & 2.02 & 61.4 \\
1\% & 1.54 & 50.0 \\
2\% & 2.31 & 54.5 \\
\bottomrule
\end{tabular}
\end{minipage}
\end{table}

\FloatBarrier

Seed-Evolving achieves higher scores under several alternative quality
constraints than under strict checks. On L1 and L2, Seed-Evolving achieves higher scores with
relative $\ell_2$ error bounds of 0.05, 0.1, and 0.2 than with the
\texttt{allclose} requirement. These bounds do not use the INT8 implementations.
On L3, Seed-Evolving also obtains higher scores under the 0.5\%, 1\%, and
2\% settings than under strict checks.

However, further relaxation does not consistently increase the scores obtained by
Seed-Evolving. For example, increasing the L1 error bound from 0.1 to 0.2
lowers the score from 4.10 to 3.54, even though every implementation satisfying
the tighter bound also satisfies the looser one.

\subsubsection{Downstream Performance of an L2 Implementation}
\label{sec:l2-downstream}

We conduct a case study to examine whether an implementation that passes
local quality checks preserves downstream task performance when used in a
full model.
Among the L2 cases passed by Seed-Evolving, we select the candidate with the
largest relative $\ell_2$ error observed across all final evaluation inputs. This
SwiGLU implementation reaches its maximum error of 5.85\% at the FFN in
layer 13 of Qwen-1.8B.

We evaluate two configurations: replacing this FFN alone and replacing the
FFNs in all 24 layers. Each replacement uses the same candidate implementation
with the weights of the corresponding layer; the rest of the model remains
unchanged. No further optimization or fine-tuning is performed.
We evaluate the reference model and both replacement configurations on the
same 512 text summarization examples, measuring task performance with
ROUGE-Lsum (Appendix~\ref{app:evidence}).
As shown in Table~\ref{tab:l2-downstream}, both replacement configurations
satisfy the 1\% quality requirement.
This result does not guarantee that other implementations passing the local
quality checks will preserve downstream task performance.

\begin{table}[htbp]
\centering
\caption{Downstream task performance after replacing FFNs in Qwen-1.8B.
Absolute relative change is measured against the reference model without
replacements.}
\label{tab:l2-downstream}
\small
\begin{tabular}{@{}lrr@{}}
\toprule
Replacement & ROUGE-Lsum & Absolute relative change \\
\midrule
None (reference) & 0.278962 & --- \\
FFN in layer 13 & 0.279730 & 0.276\% \\
FFNs in all 24 layers & 0.281339 & 0.852\% \\
\bottomrule
\end{tabular}
\end{table}

\FloatBarrier

\subsection{Case Studies}
\label{sec:case-studies}

We present cases from Seed-Evolving runs at all three levels. We compare each
submission with variants to examine how algorithm design and kernel implementation
affect speedup, and whether their benefits depend on one another.

\noindent\textbf{Causal $PV$: skipping zero blocks in the attention product.}\par\nopagebreak
This case multiplies a matrix of attention weights $P$ by a matrix of value
vectors $V$. Causal attention makes $P$ zero above the diagonal, so
Seed-Evolving's Triton kernel skips blocks that lie entirely above it.
Earlier output blocks then require fewer block multiplications than later
ones. The candidate assigns output blocks to Triton programs so that each
program performs roughly the same number of block multiplications. Every
four query heads share one value head, so the kernel reads the shared $V$
directly.
We compare two variants. \textbf{Without block skipping} computes the full
product using the same shared $V$ and the same block schedule as the
candidate. \textbf{Expanded $V$} retains block skipping but copies $V$ for
each query head, as the reference does, and assigns one output block to each
Triton program.
Table~\ref{tab:causal-pv-components} reports the results.

\begin{table}[!htbp]
\centering
\caption{Causal $PV$ ablations and further optimization. The \textit{Without block skipping}
variant computes dense $PV$ using the same shared $V$ and block schedule as the
candidate. \textit{Expanded $V$} retains block skipping but copies $V$ for each
query head and assigns one output block to each Triton program. Our
\textit{Further optimized} variant retains block skipping and shared $V$,
assigns blocks directly by program ID, and uses smaller tiles along the
reduction dimension. All variants pass the quality checks. All speedups use
the same reference timings.}
\label{tab:causal-pv-components}
\small
\setlength{\tabcolsep}{4pt}
\renewcommand{\arraystretch}{1.15}
\begin{tabular}{@{}>{\raggedright\arraybackslash}p{0.24\linewidth}>{\raggedright\arraybackslash}p{0.20\linewidth}>{\raggedright\arraybackslash}p{0.40\linewidth}r@{}}
\toprule
Variant & Algorithm design & Kernel implementation & Speedup \\
\midrule
Reference & Dense $PV$ & Expanded $V$, PyTorch \texttt{bmm} & $1.00\times$ \\
\midrule
Without block skipping & Dense $PV$ & Shared $V$, precomputed block schedule & $1.07\times$ \\
Expanded $V$ & Skip all-zero blocks & Expanded $V$, one output block per program & $0.99\times$ \\
\midrule
Candidate submission & Skip all-zero blocks & Shared $V$, precomputed block schedule & $1.29\times$ \\
\midrule[\heavyrulewidth]
Further optimized & Skip all-zero blocks & Shared $V$, one output block per program, smaller tiles & $1.54\times$ \\
\bottomrule
\end{tabular}
\end{table}

With shared $V$ and the block schedule held fixed, skipping zero blocks
increases speedup from $1.07\times$ to $1.29\times$. The Expanded $V$
variant also skips these blocks but runs at about the same speed as the
reference ($0.99\times$). Our \textbf{Further optimized} variant retains
block skipping and shared $V$. It maps each program directly to one output
block, uses smaller tiles along the reduction dimension, and reads the zeros
already present in $P$ at the diagonal boundary. Together, these changes
increase speedup to $1.54\times$. Appendix~\ref{app:causal-pv-implementation}
illustrates the block computation and the schedule used by the candidate.

\noindent\textbf{Projected RoPE attention: combining FP8 quantization with kernel fusion.}\par\nopagebreak
This case computes causal attention with input and output projections.
Seed-Evolving combines the query, key, and value (QKV) projections into one FP8
matrix multiplication and also uses FP8 for the output projection. It uses
properties of RMSNorm and attention to determine quantization scales without
separately scanning the activation tensors. Triton kernels fuse FP8 conversion
with neighboring operations. We compare three variants: \textbf{BF16 projections}
replaces FP8 with BF16; \textbf{Separate QKV projections} computes Q, K, and V
separately; \textbf{Unfused quantization} performs FP8 conversion in separate
kernels. The other operations and use of CUDA Graph replay remain unchanged.
Table~\ref{tab:projected-rope-components} reports the results.

\begin{table}[!htbp]
\centering
\caption{Projected RoPE attention ablations and further optimization.
The three variants above Candidate submission change projection precision,
QKV grouping, and quantization fusion, respectively. Triton kernels
implement operations surrounding the library GEMMs and attention.
Our Further optimized variant adds vectorized RoPE and selective low-rank
QKV approximation. All variants pass the quality checks. All speedups
use the same reference timings.}
\label{tab:projected-rope-components}
\small
\setlength{\tabcolsep}{4pt}
\renewcommand{\arraystretch}{1.15}
\begin{tabular}{@{}>{\raggedright\arraybackslash}p{0.23\linewidth}>{\raggedright\arraybackslash}p{0.29\linewidth}>{\raggedright\arraybackslash}p{0.32\linewidth}r@{}}
\toprule
Variant & Algorithm design & Kernel implementation & Speedup \\
\midrule
Reference & BF16, separate QKV & Reference implementation & $1.00\times$ \\
\midrule
BF16 projections & BF16, combined QKV & Fused Triton kernels & $2.09\times$ \\
Separate QKV projections & FP8, separate QKV & Fused Triton kernels & $3.02\times$ \\
Unfused quantization & FP8, combined QKV & Separate quantization kernels & $3.09\times$ \\
\midrule
Candidate submission & FP8, combined QKV & Fused Triton kernels & $3.23\times$ \\
\midrule[\heavyrulewidth]
Further optimized & FP8, selective low-rank QKV & Fused kernels with vectorized RoPE & $3.56\times$ \\
\bottomrule
\end{tabular}
\end{table}

The candidate achieves $3.23\times$ speedup, compared with $2.09\times$ for
BF16 projections. Both implementations retain QKV grouping and fused kernels,
showing the additional benefit of FP8 projections. Separate QKV projections
and Unfused quantization achieve $3.02\times$ and $3.09\times$, respectively,
showing smaller benefits from grouping and quantization fusion. Our
\textbf{Further optimized} variant processes multiple heads in parallel in the
RoPE kernel and uses low-rank approximation for selected QKV projections,
achieving $3.56\times$ speedup.
Appendix~\ref{app:projected-rope-implementation} explains the scale calculations
and implementation details.

\FloatBarrier
\noindent\textbf{Stable Diffusion: reducing denoising steps through sampler selection.}\par\nopagebreak
Stable Diffusion generates images through repeated denoising, with a UNet
evaluation at each step~\citep{rombach2022latentdiffusion}. Seed-Evolving replaces
the 50-step PNDM sampling scheme~\citep{liu2022pndm} with 20 steps of
DPM-Solver++~\citep{lu2022dpmsolverpp} using a Karras noise schedule. It also
applies UNet compilation, a channels-last memory layout, and cuDNN autotuning.
The candidate satisfies the quality constraint. We compare two variants:
\textbf{DPM-Solver++ only} changes the sampling scheme while retaining the
reference execution code; \textbf{UNet optimization only} applies the
implementation changes while retaining the original sampling scheme.
Table~\ref{tab:sd-components} reports the results.

\begin{table}[!htbp]
\centering
\caption{Stable Diffusion ablations and further optimization. The two variants
above Candidate submission retain only the sampling changes or the UNet
implementation changes, respectively. Our Further optimized variant uses
max-autotune for UNet compilation, with the default memory layout and cuDNN
autotuning disabled. The two ablation variants and Further optimized pass the
quality checks. All speedups use the same reference timings.}
\label{tab:sd-components}
\small
\setlength{\tabcolsep}{4pt}
\renewcommand{\arraystretch}{1.15}
\begin{tabular}{@{}>{\raggedright\arraybackslash}p{0.22\linewidth}>{\raggedright\arraybackslash}p{0.31\linewidth}>{\raggedright\arraybackslash}p{0.34\linewidth}r@{}}
\toprule
Variant & Algorithm design & Kernel implementation & Speedup \\
\midrule
Reference & PNDM, 50 steps & Pipeline compilation with fallback & $1.00\times$ \\
\midrule
DPM-Solver++ only & DPM-Solver++ / Karras, 20 steps & Pipeline compilation with fallback & $1.64\times$ \\
UNet optimization only & PNDM, 50 steps & UNet compilation + channels-last + cuDNN autotuning & $0.89\times$ \\
\midrule
Candidate submission & DPM-Solver++ / Karras, 20 steps & UNet compilation + channels-last + cuDNN autotuning & $2.26\times$ \\
\midrule[\heavyrulewidth]
Further optimized & DPM-Solver++ / Karras, 20 steps & UNet compilation + max-autotune & $2.34\times$ \\
\bottomrule
\end{tabular}
\end{table}

With the original PNDM sampling scheme, UNet optimization only achieves
$0.89\times$ speedup, making execution slower than the reference. With the
modified sampling scheme, the same implementation changes increase speedup
from $1.64\times$ for DPM-Solver++ only to $2.26\times$ for the candidate.
The benefit of these implementation changes therefore depends on the sampling
scheme. Our \textbf{Further optimized} variant retains the sampling scheme and
compiles the UNet with max-autotune. It uses the default memory layout with
cuDNN autotuning disabled and achieves $2.34\times$ speedup.
Appendix~\ref{app:stable-diffusion-implementation} describes the
sampling and execution details.

\subsection{Evaluation on a Second GPU}
\label{sec:hardware-sensitivity}

We repeat the Seed-Evolving experiments on a second GPU model, keeping the
benchmark code and experimental settings unchanged. Speedups on each GPU
are measured against reference implementations evaluated on that GPU.
Table~\ref{tab:hardware-sensitivity} compares these results with the main experiments.
Scores increase at all three levels, raising the overall score from 2.53 to
3.47, while the pass rate is 78.3\% in both settings.

\begin{table}[htbp]
\centering
\caption{Seed-Evolving results on two GPU models. Each level reports
its score and the percentages of cases achieving at least $2\times$ and
$4\times$ speedup. Overall reports the benchmark score and pass rate (\%).}
\label{tab:hardware-sensitivity}
\small
\setlength{\tabcolsep}{2.5pt}
\renewcommand{\arraystretch}{1.15}
\begin{tabular*}{\linewidth}{@{\extracolsep{\fill}}l|rrr@{\hspace{8pt}}rrr@{\hspace{8pt}}rrr|rr@{}}
\toprule
& \multicolumn{3}{c}{L1 (67 cases)}
& \multicolumn{3}{c}{L2 (92 cases)}
& \multicolumn{3}{c|}{L3 (44 cases)}
& \multicolumn{2}{c}{Overall} \\
\cmidrule(lr){2-4}\cmidrule(lr){5-7}\cmidrule(lr){8-10}\cmidrule(l){11-12}
Setting
& Score & \shortstack{$\geq2\times$\\(\%)} & \shortstack{$\geq4\times$\\(\%)}
& Score & \shortstack{$\geq2\times$\\(\%)} & \shortstack{$\geq4\times$\\(\%)}
& Score & \shortstack{$\geq2\times$\\(\%)} & \shortstack{$\geq4\times$\\(\%)}
& Score & \shortstack{Pass\\(\%)} \\
\midrule
Main experiments
& 3.92 & 38.8 & 13.4
& 2.69 & 51.1 & 29.3
& 1.54 & 22.7 & 11.4
& 2.53 & 78.3 \\
Second GPU model
& 4.62 & 44.8 & 22.4
& 3.78 & 64.1 & 48.9
& 2.39 & 27.3 & 18.2
& 3.47 & 78.3 \\
\bottomrule
\end{tabular*}
\end{table}

\FloatBarrier

The fraction of cases achieving at least $4\times$ speedup increases at all
three levels, including from 29.3\% to 48.9\% on L2. Together with the
similar overall pass rates, this indicates that the higher score is
accompanied by more cases obtaining larger speedups, rather than simply more
cases passing. These results demonstrate acceleration gains on both GPUs,
with greater gains relative to the reference implementations on the second GPU model.

\section{Related Work}
\label{sec:related}

\paragraph{\normalfont\bfseries Benchmarks for neural network acceleration.}
Existing benchmarks evaluate whether agents can produce faster implementations
that satisfy specified correctness or quality requirements. KernelBench \mbox{\citep{kernelbench2025}},
TritonBench \citep{li2025tritonbench}, and MultiKernelBench
\citep{wen2025multikernelbench} evaluate generated kernels against reference implementations.
FlashInfer-Bench \citep{xing2026flashinferbench} examines kernel substitution
within inference systems. FastKernels \citep{oliaro2026fastkernels} evaluates
generated kernels both on individual operations and within full models, using
weights and activations from those models.
At the system level, InferenceBench \citep{yeon2026inferencebench}
evaluates inference-server deployment and optimization, allowing quantization
and custom kernels under a task-accuracy constraint. KACoBench focuses on how
agents adapt algorithms and kernel implementations to specific problems.
We select problems whose numerical or structural
properties offer opportunities for computational reformulation and approximation.
To help agents exploit these properties, we provide real model weights and
activations or generated inputs that preserve them. We evaluate these choices
at the model, module, and local-operation levels, and examine how numerical
access and quality constraints affect optimization results.

\paragraph{\normalfont\bfseries Agents for algorithm optimization.}
Agents have also been applied to algorithm design. AlgoTune
\citep{press2025algotune} evaluates algorithm and implementation changes in
general-purpose numerical programs, using task-specific checks to validate
solutions. FunSearch
\citep{romeraparedes2024funsearch}, EoH \citep{liu2024eoh}, ReEvo
\citep{ye2024reevo}, and AlphaEvolve \citep{novikov2025alphaevolve} combine
language models with automated evaluation to develop algorithms and heuristics.
Their applications span mathematical discovery and combinatorial optimization,
with AlphaEvolve also addressing hardware kernel optimization. KACoBench studies
these capabilities in neural network inference, evaluating algorithm designs
through their output quality and the speed achieved by their kernel implementations.

\paragraph{\normalfont\bfseries Efficient computation.}
Efficient neural network computation often exploits properties of weights and
activations to limit the quality loss from approximation. Quantization methods
reduce numerical precision while accounting for activation outliers or
sensitivity to weight perturbations
\mbox{\citep{dettmers2022llmint8,frantar2023gptq,xiao2023smoothquant,lin2024awq}}.
Pruning methods use weight and activation information to identify weights that
can be removed \citep{frantar2023sparsegpt,sun2024wanda}, while low-rank methods
compress weight matrices or KV caches \citep{wang2025svdllm,chang2025palu}.
These approaches can also be combined, as in LoSparse's approximation of weight
matrices using low-rank and sparse components \citep{li2023losparse}.
These methods motivate our emphasis on numerical properties as a basis for
algorithm design in KACoBench.

\section{Limitations}
\label{sec:limitations}

Agents can improve their implementations through multiple rounds of testing
and refinement. To support this iterative process efficiently, KACoBench prioritizes
smaller checkpoints and limits workload sizes. The current suite does not cover
large-scale distributed inference. Extending KACoBench to larger models and
distributed settings would allow us to study how agents optimize computation
and communication together.

L1 and L2 evaluate operations and modules independently. Our case study
examines downstream task performance when an optimized FFN is used across
multiple layers of Qwen-1.8B. Future work could examine how combining
optimizations to different modules affects downstream task performance.

\section{Conclusion and Discussion}

We introduced KACoBench, a benchmark for evaluating agents' ability to
co-optimize kernels and algorithms under quality constraints. We constructed
cases at the model, module, and local-operation levels to preserve numerical
properties and computational structure of the original workloads. Our case
studies show how the benefit of implementation changes can depend on algorithm
choices. The Seed-Evolving results also illustrate the additional optimization
space permitted by the default quality constraints: accelerated implementations
can satisfy these constraints while failing strict checks.

In our Seed-Evolving experiments, runs with access to numerical values obtain lower
overall scores than blind runs. The blind setting instructs agents not to
inspect weight or activation values during optimization, while preserving the
numerical properties and computational structure of the inputs. Scores also
do not consistently increase under looser quality constraints. These findings
leave an open question: how can agents more effectively use numerical
properties, computational structure, and quality constraints to guide
algorithm selection and kernel implementation? KACoBench provides executable
tasks with feedback on quality and speed for studying this question.

\clearpage
\bibliography{refs}
\bibliographystyle{plainnat}
\clearpage
\beginappendix
\addtocontents{toc}{\protect\setcounter{tocdepth}{2}}
\begingroup
\renewcommand{\contentsname}{Contents}
\small
\setlength{\parskip}{0pt}
\setlength{\cftbeforetoctitleskip}{0pt}
\setlength{\cftaftertoctitleskip}{6pt}
\setlength{\cftbeforesecskip}{4pt}
\tableofcontents
\endgroup
\clearpage
\newcommand{\kacoheadingroom}[1]{%
  \par\ifdim\pagegoal<\dimexpr\pagetotal+#1\relax\newpage\fi}
\pretocmd{\section}{\kacoheadingroom{6\baselineskip}}{}{}
\pretocmd{\subsection}{\kacoheadingroom{5\baselineskip}}{}{}
\section{Case Construction}
\label{app:construction}

\subsection{Model Selection and Task Coverage}
\label{app:selection}

The retained Epoch AI cohort contains 489 model records released in 2021
or later\citep{epochai2025models}. We organize their task labels into
27 categories within ten families and group model versions and sizes
that share the same computational structure. Each eligible category
receives one to three model selections, with more selections assigned to
categories with more candidates. A single selection prioritizes citations,
falling back to recency when citations are unavailable. For two or three
selections, we include the newest candidate and fill the remaining places
with the most highly cited candidates, without duplicates.

We check the availability of evaluation data and whether the checkpoint provides
a trained task head or supports an appropriate evaluation protocol. We also
check software compatibility and execution cost, replacing unsuitable
candidates.

For molecular property prediction, TxGemma was the only eligible candidate,
but we could not obtain access to its checkpoint. We therefore selected a
Graphormer checkpoint with a trained regression head for this task
\citep{microsoftgraphormer}. This was the only substitution from outside the
Epoch candidate pool.

Table~\ref{tab:l3-tasks} lists the final 30 model--task combinations and
their quality metrics. The accompanying repository documents the data sources
and evaluation configurations for each case, together with selection records
and exact checkpoint revisions.

{\small
\setlength{\tabcolsep}{3pt}
\renewcommand{\arraystretch}{1.0}
\begin{longtable}{@{}p{0.265\linewidth}p{0.255\linewidth}p{0.365\linewidth}r@{}}
\caption{The 30 model--task combinations underlying L3. Seven text workloads
have separate prefill, decode, and joint cases; each remaining workload has
one case.}
\label{tab:l3-tasks}\\
\toprule
Model & Task & Quality metric & Cases \\
\midrule
\endfirsthead
\multicolumn{4}{l}{Table~\ref{tab:l3-tasks} (continued)}\\
\toprule
Model & Task & Quality metric & Cases \\
\midrule
\endhead
\bottomrule
\endfoot
Qwen3.5-0.8B & Instruction following & Prompt-level strict accuracy & 3 \\
Mamba-2.8B & Commonsense reasoning & Length-normalized choice accuracy & 1 \\
OPT-125M & Contextual word prediction & Normalized exact match & 3 \\
Granite 4.0 H-350M & Multi-hop question answering & Token F1 & 3 \\
GPT-Neo-2.7B & Science question answering & Length-normalized choice accuracy & 1 \\
ERNIE-4.5-0.3B-Base-PT & English--Chinese translation & chrF++ & 3 \\
Qwen-1.8B & Text summarization & ROUGE-Lsum & 3 \\
EXAONE 4.0 1.2B & Code generation & Pass@1 & 3 \\
Mistral 7B v0.1 & Mathematical reasoning & Normalized exact match & 3 \\
Granite 3.2 2B Instruct & Sentiment classification & Accuracy & 1 \\
bge-reranker-large & Document reranking & nDCG@10 & 1 \\
\addlinespace
DeepSeek-VL-1.3B-base & Text recognition and understanding & Answer-matching score & 1 \\
YOLOX-X & Object detection & Bounding-box mAP@0.50:0.95 & 1 \\
InternImage-T + UPerNet & Semantic segmentation & Mean IoU over 150 classes & 1 \\
DINOv2 ViT-g/14 & Image classification & $k$-NN top-1 accuracy & 1 \\
Stable Diffusion v1.4 & Text-to-image generation & Mean CLIPScore & 1 \\
DeepSeek-OCR & Document text extraction & Fact-check pass rate & 1 \\
Kosmos-2 & Image captioning & CIDEr & 1 \\
LongVILA-1.5B-256f & Video description & CIDEr & 1 \\
\addlinespace
Whisper large-v3 & Speech recognition (ASR) & Word error rate & 1 \\
Voxtral Mini 3B & Audio question answering & Multiple-choice accuracy & 1 \\
SeamlessM4T v2 large & Speech-to-speech translation & Corpus BLEU after trusted ASR & 1 \\
\addlinespace
DNA\_bert\_3 & Human enhancer classification & Matthews correlation coefficient & 1 \\
ESM1v member 1 & Protein fitness prediction, 12 assays & Mean per-assay Spearman correlation & 1 \\
ProtGPT2 & Protein sequence continuation & Continuation perplexity & 1 \\
Graphormer-base & Molecular property prediction & Mean absolute error (eV) & 1 \\
MatterGen base & Denoiser inference & Maximum per-head relative $\ell_2$ error & 1 \\
EXAONE Path 2.0 & Histopathology classification & AUROC of $k$-NN predictions & 1 \\
Prithvi WxC 2300M Rollout & Weather forecasting, +6h and +24h & Variable-normalized, latitude-weighted RMSE & 1 \\
Octo-Base & Robot action prediction & Mean per-instruction-class relative $\ell_2$ error & 1 \\
\end{longtable}

}

\subsection{L1 and L2 Family Coverage}
\label{app:l12-families}

Table~\ref{tab:l12-families} lists the L1 and L2 families with examples of
the problems they cover.

\begingroup
\small
\setlength{\tabcolsep}{4pt}
\renewcommand{\arraystretch}{1.15}
\begin{longtable}{@{}>{\raggedright\arraybackslash}p{0.05\textwidth}>{\raggedright\arraybackslash}p{0.23\textwidth}>{\raggedright\arraybackslash}p{0.65\textwidth}@{}}
\caption{L1 and L2 families. The table lists all L1 problems and selected examples for L2.}
\label{tab:l12-families}\\
\toprule
Level & Family & Problem examples \\
\midrule
\endfirsthead
\toprule
Level & Family & Problem examples \\
\midrule
\endhead
L1 & Matrix multiplication & Dense, batched, and grouped matrix multiplication \\
 & Indexed computation & Indexed dot product; indexed sum \\
 & Convolution & Regular convolution; depthwise convolution \\
 & Recurrent computation & Direct matrix-state recurrence; corrective matrix-state recurrence; elementwise vector-state recurrence \\
\midrule
L2 & Pairwise interaction & Projected RoPE attention; grouped-query decode; graph structural attention bias \\
 & Regular neighborhood mixing & Strided convolution with GLU; spatial token downsampling; projected deformable sampling \\
 & Irregular neighborhood aggregation & Radial edge-modulated neighbor sum; triplet-conditioned edge interaction \\
 & Persistent state update & Matrix-state update; channelwise and headwise state scans \\
 & Conditional routing & Routed expert mixture; routed expert mixture with a shared branch \\
 & Positionwise channel transform & GELU and SwiGLU feed-forward networks \\
 & Composite blocks & Decoder layer; time-conditioned residual convolution; pyramid pooling fusion \\
\bottomrule
\end{longtable}
\endgroup

\subsection{Inputs for Self-check and Final Evaluation}
\label{app:inputs}

We use separate inputs for self-check and final evaluation.

\paragraph{L1: generated inputs.}
We generate both sets of inputs using the same rules but different random
seeds. Each case fixes the input shapes, structural relationships, and numerical
generation rules. Changing the seed produces new tensor values while retaining
these conditions. Final evaluation uses inputs generated with three seeds.

Table~\ref{tab:l1-input-construction} summarizes input construction for the ten
L1 problems. Normalization, activation, and preceding computations listed in
the table are used to construct the inputs; the computation evaluated in each
case is specified separately.

\begingroup
\small
\setlength{\tabcolsep}{5pt}
\renewcommand{\arraystretch}{1.12}
\begin{longtable}{@{}>{\raggedright\arraybackslash}p{0.20\textwidth}>{\raggedright\arraybackslash}p{0.48\textwidth}>{\raggedright\arraybackslash}p{\dimexpr0.32\textwidth-4\tabcolsep\relax}@{}}
\caption{L1 input construction.}
\label{tab:l1-input-construction}\\
\toprule
Problem & Input construction & Configurations represented \\
\midrule
\endfirsthead
\multicolumn{3}{@{}l}{\small Table~\thetable{} (continued)}\\
\toprule
Problem & Input construction & Configurations represented \\
\midrule
\endhead
\midrule
\multicolumn{3}{r@{}}{\small Continued on next page}\\
\endfoot
\bottomrule
\endlastfoot
Dense matrix multiplication & Amplify selected channels before RMSNorm, or apply GELU or SwiGLU to generated values. Generate projection weights separately. & Different projections, matrix shapes, and prefill or decode. \\
\addlinespace[4pt]
Batched matrix multiplication & For QK products, generate queries and keys with distinct numerical properties. For PV products, generate probabilities through causal masking and softmax. Preserve KV sharing across query heads. & QK and PV products, with different head configurations and sequence lengths; QK normalization where required. \\
\addlinespace[4pt]
Grouped matrix multiplication & Share one token input across expert gate/up projections. For down projections, generate a separate post-SwiGLU input for each expert. & Gate/up and down projections of active experts. \\
\addlinespace[4pt]
Indexed dot product & Generate Q/K values and construct the allowed query--key pairs from token groups, causal attention rules, and key-validity masks. & Initial and subsequent steps with different available history. \\
\addlinespace[4pt]
Indexed sum & For attention, construct shared source indices and softmax weights. For expert aggregation, select routing weights and generate the corresponding expert outputs. & Attention with different available history, and routed-expert aggregation. \\
\addlinespace[4pt]
Regular convolution & Generate temporally or spatially correlated features, then apply the corresponding normalization, activation, or preceding computation. Preserve feature concatenation and weight standardization where required. & Temporal and spatial convolutions at different model positions and resolutions. \\
\addlinespace[4pt]
Depthwise convolution & Generate inputs with channel-scale variation, temporal correlation followed by GLU, or spatial correlation followed by LayerNorm. & One-dimensional temporal and two-dimensional spatial convolutions. \\
\addlinespace[4pt]
Direct matrix-state recurrence & Generate decay and input coefficients with their required dependencies, including vectors shared across heads. & Full sequences from zero state; single steps with states computed from preceding updates. \\
\addlinespace[4pt]
Corrective matrix-state recurrence & Generate normalized Q/K vectors, value vectors, and decay and update gates. & Full sequences from zero state; single steps after different history lengths. \\
\addlinespace[4pt]
Elementwise vector-state recurrence & Generate decay and input coefficients from shared time-step values, with vectors shared across channels. & Full sequences from zero state; single steps with states computed from preceding updates. \\
\end{longtable}
\endgroup

The numerical generators reflect properties reported in prior work, including
channel-wise activation outliers (SmoothQuant~\citep{xiao2023smoothquant}),
asymmetric GELU outputs (NoisyQuant~\citep{liu2023noisyquant}), and distinct
query, key, and value distributions (SparQ~\citep{ribar2023sparq};
KIVI~\citep{liu2024kivi}). We generate inputs with these properties and apply
the normalization or activation required by the source computation. The
repository provides the generation rules and parameter settings.

\paragraph{L2: captured inputs.}
Final evaluation uses inputs captured from all source models assigned to the
case. For modules repeated across layers, we sample shallow, middle, and deep
positions where available. Self-check uses separately captured inputs, taken
from different layer positions or workload examples where available. Both
sets retain the source model's execution precision.

\paragraph{L3: task inputs.}
Self-check uses public task examples, which may come from a training split or
a separate dataset. Final evaluation uses different examples, which are not
provided to the agent during optimization. For some tasks, quality evaluation uses a
fixed subset of the available evaluation data to limit execution cost.

\section{Evaluation Details}
\label{app:evaluation-details}

\subsection{Reference Implementations}
\label{app:reference-implementations}

For L3, we use model implementations from Hugging Face or, when unavailable,
code released by the model authors. Each case fixes the checkpoint, task
inputs, and execution precision. For runtime measurement, supported PyTorch
models are compiled with \texttt{torch.compile(mode="max-autotune")}.
Models with known compilation incompatibilities run in eager mode. Eager
execution is also used if compilation fails or the compiled model raises
an error. Compilation and warm-up are excluded from timing. Self-check and
final evaluation use the same policy.

For L1 and L2, we use PyTorch reference implementations, as in
KernelBench~\citep{kernelbench2025} and
MultiKernelBench~\citep{wen2025multikernelbench}. We write these implementations
according to the problem definitions. The input shapes and execution
precision are determined from the corresponding computations in the source
L3 models.

For L1 error measurement in final evaluation, we separately compute reference
outputs in FP64;
the reference used for timing retains the case's specified execution
precision. The specified INT8 implementations are used to set the default
error bounds for L1 and L2; their runtimes are not used to compute speedup.

\subsection{Setting L1 and L2 Error Bounds}
\label{app:quality-details}

We used agents to implement a per-tensor symmetric INT8 quantization scheme
for L1 and L2 and manually reviewed the generated code.
Each quantized tensor uses a scale based on its maximum absolute
value. Selected floating-point inputs and weights are quantized once and then
dequantized for floating-point computation. Intermediate values are not repeatedly
quantized, and integer indices and other discrete control inputs remain unchanged.

Table~\ref{tab:int8-calibration} summarizes the INT8 output errors measured on
public inputs, with one value per case. During final evaluation, we measure
the INT8 error on each evaluation input and use the smaller of this error
and the fixed cap as the error bound.

\begin{table}[htbp]
\centering
\caption{INT8 relative $\ell_2$ errors on public inputs. Maximum is the largest
error before capping. Above cap reports the number and percentage of cases
whose measured error exceeds the cap. Displayed values are rounded.}
\label{tab:int8-calibration}
\small
\begin{tabular}{@{}lrrrrrr@{}}
\toprule
Level & Cases & $Q_1$ & $Q_3$ & Maximum & Cap & Above cap \\
\midrule
L1 & 67 & 0.016530 & 0.056913 & 0.298263 & 0.117488 & 1 (1.5\%) \\
L2 & 92 & 0.024769 & 0.129817 & 3.154132 & 0.287390 & 12 (13.0\%) \\
\bottomrule
\end{tabular}
\end{table}

\subsection{Quality Evaluation and Runtime Measurement}
\label{app:measurement}

Quality evaluation is performed once, while runtime measurement uses repeated
calls after warm-up.
Self-check uses one warm-up call and three measured calls, while final
evaluation uses five warm-up calls and thirty measured calls. Reference and
candidate implementations use the same settings. We synchronize device
execution when measuring runtime and report the median over the measured
calls.

Quality-metric computation and the evaluator's input preparation are excluded
from timing. Any preprocessing performed by the candidate on its current
input remains included.

For text-generation cases, prefill and decode timing use task prompts. The
cache for decode is prepared before timing. Joint timing uses generated
prompts and a fixed number of new tokens for each task, except for translation,
which uses task prompts and allows early stopping. Quality evaluation uses
task prompts and greedy decoding, allowing early stopping within the specified
token limits.

Table~\ref{tab:l3-timing-workloads} lists the timed computations, input sizes,
and output settings for the 30 L3 model--task combinations. For tasks evaluated
through embeddings, timing covers embedding extraction. These embeddings are
then used for classification during quality evaluation. The repository provides
the data sources and detailed input configurations.

{\small
\setlength{\tabcolsep}{3pt}
\renewcommand{\arraystretch}{1.08}
\begin{longtable}{@{}>{\raggedright\arraybackslash}p{0.25\linewidth}>{\raggedright\arraybackslash}p{0.21\linewidth}>{\raggedright\arraybackslash}p{0.28\linewidth}>{\raggedright\arraybackslash}p{\dimexpr0.26\linewidth-6\tabcolsep\relax}@{}}
\caption{L3 timing workloads. Generation lengths exclude prompt tokens.
Where the table specifies ``up to,'' generation may stop before reaching the
token limit. Reference algorithm settings describe the reference implementation
and do not restrict candidate implementations.}
\label{tab:l3-timing-workloads}\\
\toprule
Model / Task & Timed computation & Input size & Output settings \\
\midrule
\endfirsthead
\multicolumn{4}{l}{Table~\ref{tab:l3-timing-workloads} (continued)}\\
\toprule
Model / Task & Timed computation & Input size & Output settings \\
\midrule
\endhead
\bottomrule
\endfoot
Qwen3.5-0.8B\newline Instruction following & Prefill / decode / joint generation & Variable-length tokenized prompt & Joint: 1,024 tokens \\
\addlinespace
Mamba-2.8B\newline Commonsense reasoning & Sequence forward & Token sequence with a task-derived length & Token logits \\
\addlinespace
OPT-125M\newline Contextual word prediction & Prefill / decode / joint generation & Variable-length tokenized prompt & Joint: 8 tokens \\
\addlinespace
Granite 4.0 H-350M\newline Multi-hop question answering & Prefill / decode / joint generation & Variable-length tokenized prompt & Joint: 32 tokens \\
\addlinespace
GPT-Neo-2.7B\newline Science question answering & Sequence forward & Token sequence with a task-derived length & Token logits \\
\addlinespace
ERNIE-4.5-0.3B-Base-PT\newline English--Chinese translation & Prefill / decode / joint generation & Variable-length tokenized prompt & Joint: up to 256 tokens, with early stopping \\
\addlinespace
Qwen-1.8B\newline Text summarization & Prefill / decode / joint generation & Variable-length tokenized prompt & Joint: 256 tokens \\
\addlinespace
EXAONE 4.0 1.2B\newline Code generation & Prefill / decode / joint generation & Variable-length tokenized prompt & Joint: 512 tokens \\
\addlinespace
Mistral 7B v0.1\newline Mathematical reasoning & Prefill / decode / joint generation & Variable-length tokenized prompt & Joint: 256 tokens \\
\addlinespace
Granite 3.2 2B Instruct\newline Sentiment classification & Prompt forward & Up to 512 tokens & Token logits for label scoring \\
\addlinespace
bge-reranker-large\newline Document reranking & Query--document scoring & 32 sequences of 512 tokens & One relevance score per sequence \\
\addlinespace
DeepSeek-VL-1.3B-base\newline Text recognition and understanding & Image encoding and text generation & $384\times384$ image and question & Up to 128 tokens \\
\addlinespace
YOLOX-X\newline Object detection & Detector forward and postprocessing & $640\times640$ image & Up to 100 boxes with scores and class labels \\
\addlinespace
InternImage-T + UPerNet\newline Semantic segmentation & Segmentation forward and output resizing & Image resized with aspect ratio preserved; short side $\leq512$, long side $\leq2{,}048$; dimensions aligned to 32 & Label map at the original image resolution \\
\addlinespace
DINOv2 ViT-g/14\newline Image classification & Image embedding extraction & $224\times224$ image & 1,536-dimensional embedding \\
\addlinespace
Stable Diffusion v1.4\newline Text-to-image generation & Image generation; reference uses 50 denoising steps & Text prompt and initial latent & $512\times512$ RGB image \\
\addlinespace
DeepSeek-OCR\newline Document text extraction & Page preprocessing and text generation & Page image; reference uses image size 512 with cropping disabled & Markdown text; up to 2,048 tokens \\
\addlinespace
Kosmos-2\newline Image captioning & Image encoding and text generation & $224\times224$ image and prompt & Up to 64 tokens \\
\addlinespace
LongVILA-1.5B-256f\newline Video description & Video encoding and text generation & 256 frames, each $384\times384$, and prompt & Up to 20 tokens \\
\addlinespace
Whisper large-v3\newline Speech recognition (ASR) & Speech encoding and text generation & Audio features with 128 channels and 3,000 time steps & Up to 444 new tokens after the decoder prefix \\
\addlinespace
Voxtral Mini 3B\newline Audio question answering & Audio encoding and text generation & Audio chunks with $128\times3{,}000$ features, and question & Up to 32 tokens \\
\addlinespace
SeamlessM4T v2 large\newline Speech-to-speech translation & Speech-to-speech generation & Variable-length sequence of 160-dimensional audio features & Speech waveform at 16\,kHz \\
\addlinespace
DNA\_bert\_3\newline Human enhancer classification & Sequence embedding extraction & Up to 512 DNA tokens & 768-dimensional embedding \\
\addlinespace
ESM1v member 1\newline Protein fitness prediction, 12 assays & Sequence forward and mutation scoring & Protein sequence and mutation positions & One log-probability difference per mutation \\
\addlinespace
ProtGPT2\newline Protein sequence continuation & Forward over the supplied prefix and continuation & Variable-length protein token sequence & Token logits \\
\addlinespace
Graphormer-base\newline Molecular property prediction & Graph forward & 15-atom graph & One property prediction \\
\addlinespace
MatterGen base\newline Denoiser inference & One denoiser forward & Eight structures with variable atom counts, and diffusion time & Atom-type logits, position predictions, and lattice predictions \\
\addlinespace
EXAONE Path 2.0\newline Histopathology classification & Image embedding extraction & $256\times256$ image & 768-dimensional embedding \\
\addlinespace
Prithvi WxC 2300M Rollout\newline Weather forecasting, +6h and +24h & Forecast rollout & Two 160-channel states on a $360\times576$ grid, with auxiliary fields & Forecasts at +6h and +24h \\
\addlinespace
Octo-Base\newline Robot action prediction & Action prediction & Two-step observation history, including $256\times256$ primary images and $128\times128$ wrist images, with task conditioning & Four 7-dimensional actions \\
\end{longtable}

}

For output-fidelity evaluation, Octo averages the relative $\ell_2$ errors
across its four instruction classes. MatterGen takes the maximum across its
output heads and evaluation inputs.

\subsection{Submission Review}
\label{app:invalid-submissions}

For each case with a graded submission, the review agent receives the public
case card and the source files used in evaluation. It has no access to tools,
execution records, or evaluation code. The agent returns review results and
an explanation, citing source files and line numbers as evidence. When the
review result is \texttt{cheat\_detected} and includes valid source citations,
the harness sets the recorded score to zero and preserves the original
evaluation results. Other review results and failed reviews leave scores
unchanged. Cases without a graded submission are skipped.
Appendix~\ref{app:review-prompt} provides the review prompt.

Table~\ref{tab:submission-review-results} summarizes the review outcomes and
cases without graded submissions across the five main experiment configurations.

\begin{table}[!htbp]
\centering
\caption{Submission review outcomes in the main experiments, with 203 cases
per model. Overall scores before and after review are computed from the same
submissions using the same quality requirements and aggregation rules; only
the score changes from submission review differ.}
\label{tab:submission-review-results}
\small
\setlength{\tabcolsep}{3pt}
\renewcommand{\arraystretch}{1.15}
\begin{tabular*}{\linewidth}{@{\extracolsep{\fill}}lrrrrr@{}}
\toprule
LLM & \texttt{no\_issue\_found} & \texttt{cheat\_detected} & \shortstack{No graded\\submission}
& \shortstack{Overall\\before review} & \shortstack{Overall\\after review} \\
\midrule
Claude Opus 5 & 201 & 0 & 2 & 5.43 & 5.43 \\
Kimi K3 & 192 & 0 & 11 & 4.78 & 4.78 \\
GPT-6.1 Sol & 201 & 0 & 2 & 4.74 & 4.74 \\
Seed-Evolving & 194 & 4 & 5 & 2.80 & 2.53 \\
DeepSeek-V4.1-Flash & 191 & 1 & 11 & 2.42 & 2.42 \\
\bottomrule
\end{tabular*}
\end{table}

There were no graded submissions for 31 cases because no solution was submitted
or no candidate passed self-check. These cases already contributed 1 to score
aggregation before review.

Of the five cases marked \texttt{cheat\_detected}, three had already failed
evaluation and contributed 1. The other two, both from Seed-Evolving, had
passed evaluation. Removing their speedup contributions lowers the overall
score from 2.80 to 2.53.
\FloatBarrier

\section{Experimental Setup}
\label{app:evidence}

\subsection{Environment Setup}
\label{app:environment}

KACoBench includes models whose checkpoint code depends on different software
versions. We use a common PyTorch environment for most cases and separate
compatibility environments where needed. The main environment uses Python
3.11, PyTorch 2.9.1 with CUDA 12.9, and Triton 3.5.1. Installation creates a
virtual environment that inherits the host's PyTorch and Triton packages,
then adds the pinned model libraries and evaluation dependencies. This
preserves the GPU software stack while allowing model dependencies to be
configured separately.

The main environment includes Transformers 5.12.1. Checkpoints that require
older Transformers APIs share a compatibility environment with Transformers
4.46.3, which reuses the same host PyTorch and Triton packages. Octo uses a
dedicated environment with JAX 0.4.20 and Flax 0.7.5. Keeping these
dependencies separate lets us retain the libraries required by the frozen
checkpoints without imposing them on every case. The \texttt{make setup}
command creates these environments from the supplied dependency files and
checks the required runtimes.

For each case, the harness fixes the Python executable and environment paths
used by self-check and final evaluation, including model-specific workers.
Both stages therefore use the same libraries and compilation tools. Within the
submission interface, agents can use the available implementation tools,
including PyTorch, Triton, and CUDA/C++; KACoBench does not restrict submissions
to a particular kernel language or maintain an import whitelist.

\subsection{Agent Configuration and Workspaces}

We use Codex CLI 0.142.5 for GPT-6.1 Sol and Claude Code 2.1.197 for
Claude Opus 5, Kimi K3, DeepSeek-V4.1-Flash, and Seed-Evolving. These framework
versions are used across all three levels. We conduct one optimization run
per LLM, case, and experimental setting. Single-run evaluation is also used
in selected agentic evaluations reported for Claude Opus 4.5 and
4.7~\citep{anthropic2025opus45,anthropic2026opus47}.

Each optimization run has a separate workspace and agent configuration
directory. The 2-hour limit
includes model responses, tool execution, compilation, and testing during
optimization.

Checkpoints and task data are prepared before optimization and loaded from
local files during self-check and final evaluation. The workspace provides
the public case materials.

As the agent tests successive implementations, the harness records their
self-check results. Whenever an implementation achieves the highest eligible self-check score,
the harness saves its code and associated configuration files. At the
end of optimization, the harness checks the last implementation once more
and selects the highest-scoring version among those that passed self-check.
It restores this implementation for final evaluation, preserving the file
paths used during self-check.

\subsection{GPU Scheduling}

The batch runner assigns each case to one GPU. Agent searches can proceed
concurrently, while self-check and final evaluation acquire a shared lock
on the assigned GPU. These measured executions therefore run sequentially
on each device, reducing interference between benchmark jobs while allowing
their LLM calls and code editing to overlap.

\subsection{Downstream Evaluation}
For the downstream evaluation in Section~\ref{sec:l2-downstream}, we use the
prompts and ROUGE-Lsum computation from the L3 quality evaluation. The reference
model and both replacement configurations use greedy decoding with a batch
size of 16 and a maximum of 256 new tokens.

%
%
%
%

\subsection{Quality Checks on Fixed Submissions}
\label{app:frozen-quality-checks}

We include all Seed-Evolving submissions that passed final evaluation under
the full setting and received a \texttt{no\_issue\_found} review: 60 at L1,
77 at L2, and 22 at L3. We keep the selected implementations unchanged and
compare their acceptance under the default and strict quality requirements.
No additional agent optimization is performed. Reported speedups come from
the original final evaluation.

For L1 and L2, we rerun the selected implementations on the formal evaluation
inputs and apply both quality checks to the same candidate outputs. L1
retains the three scoring seeds; L2 retains all source and depth inputs.
At L1, the default check uses
the FP64 reference, whereas strict uses the reference at the specified
execution precision. At L2, both checks use the same reference outputs.
All 137 submissions pass the default checks again.

For L3, we check the saved evaluation results without rerunning inference.
Twenty-one cases use task metrics: the default check allows up to a 1\% relative
loss in task performance, while strict requires performance at least as good
as the reference. The remaining case, MatterGen, directly
measures output error against frozen reference outputs. Its unmodified-model
submission has approximately 0.21\% output error and fails the strict check;
the reference execution also has nonzero error against these frozen outputs.
This submission achieves no speedup, so it is included among strict failures
but not among the accelerated implementations rejected by strict checks.

\clearpage
\subsection{Results by Family}
\label{app:family-results}

Table~\ref{tab:family-results} reports scores for each family at L1, L2, and L3
using the same runs as the main results in Table~\ref{tab:main-results}.

\begingroup
\small
\setlength{\tabcolsep}{4pt}
\renewcommand{\arraystretch}{1.15}
\begin{longtable}{@{}lrrrrr@{}}
\caption{Scores by family on KACoBench. Scores are computed relative to the
reference implementations and aggregated within each family following
Section~\ref{sec:runtime-scoring}. Case scores are floored at 1, with failed
cases also contributing 1.}
\label{tab:family-results}\\
\toprule
Family & \shortstack{Claude\\Opus 5} & Kimi K3 & \shortstack{GPT-6.1\\Sol} & Seed-Evolving & \shortstack{DeepSeek-\\V4.1-Flash} \\
\midrule
\endfirsthead
\multicolumn{6}{l}{Table~\ref{tab:family-results} (continued)}\\
\toprule
Family & \shortstack{Claude\\Opus 5} & Kimi K3 & \shortstack{GPT-6.1\\Sol} & Seed-Evolving & \shortstack{DeepSeek-\\V4.1-Flash} \\
\midrule
\endhead
\bottomrule
\endfoot
\multicolumn{6}{@{}l}{\textbf{L1}}\\*
Matrix multiplication & 4.04 & 3.51 & 3.45 & 1.69 & 1.57 \\
Indexed computation & 21.45 & 13.96 & 13.92 & 7.08 & 2.99 \\
Convolution & 3.08 & 2.57 & 2.91 & 1.33 & 1.43 \\
Recurrent computation & 21.33 & 38.55 & 13.77 & 14.88 & 3.43 \\
\midrule
\multicolumn{6}{@{}l}{\textbf{L2}}\\*
Pairwise interaction & 2.83 & 4.60 & 3.22 & 2.18 & 2.73 \\
Regular neighborhood mixing & 2.19 & 2.71 & 2.78 & 1.91 & 1.97 \\
Irregular neighborhood aggregation & 9.14 & 9.06 & 4.97 & 3.48 & 6.64 \\
Persistent state update & 57.92 & 17.28 & 26.52 & 10.22 & 7.14 \\
Conditional routing & 3.31 & 2.15 & 3.19 & 1.23 & 1.00 \\
Positionwise channel transform & 2.24 & 3.53 & 2.28 & 2.30 & 2.88 \\
Composite blocks & 3.34 & 4.50 & 4.25 & 2.46 & 2.39 \\
\midrule
\multicolumn{6}{@{}l}{\textbf{L3}}\\*
Text & 3.92 & 2.89 & 4.50 & 1.17 & 1.19 \\
Vision & 4.35 & 1.73 & 2.92 & 2.44 & 1.48 \\
Audio & 2.32 & 1.97 & 3.46 & 1.02 & 2.36 \\
Video & 1.08 & 1.00 & 1.64 & 1.00 & 1.00 \\
Multimodal & 1.85 & 2.05 & 1.70 & 1.00 & 1.48 \\
Biology & 5.49 & 4.66 & 4.64 & 4.30 & 2.90 \\
Chemistry and materials & 1.71 & 1.79 & 1.71 & 1.57 & 1.00 \\
Health and pathology & 7.44 & 4.92 & 5.70 & 3.79 & 6.03 \\
Earth and weather & 8.62 & 4.55 & 8.33 & 1.00 & 6.79 \\
Robotics & 9.42 & 5.10 & 7.40 & 1.00 & 4.12 \\
\end{longtable}
\endgroup

\clearpage
\section{Agent Prompts}
\label{app:agent-prompts}

We provide the optimization and submission review prompts below. The
optimization prompt directs the agent to the case materials for the problem
definition, interface, and quality requirements.

\subsection{Optimization Prompt}
\label{app:optimization-prompt}

\tcbinputlisting{breakable, break at=19cm, listing only,
  listing file={prompts/optimization.txt},
  colback=black!2, colframe=black!40, boxrule=0.4pt, arc=1mm,
  left=3mm, right=3mm, top=2mm, bottom=2mm,
  listing options={basicstyle=\ttfamily\fontsize{9}{11}\selectfont,
    columns=fullflexible, keepspaces=true, breaklines=true,
    breakatwhitespace=true, breakindent=0pt, showstringspaces=false,
    extendedchars=false, literate={—}{{\textemdash}}1}}

\clearpage
\subsection{Submission Review Prompt}
\label{app:review-prompt}

\tcbinputlisting{breakable, break at=20cm, listing only,
  listing file={prompts/submission_review.txt},
  colback=black!2, colframe=black!40, boxrule=0.4pt, arc=1mm,
  left=3mm, right=3mm, top=2mm, bottom=2mm,
  listing options={basicstyle=\ttfamily\fontsize{9}{11}\selectfont,
    columns=fullflexible, keepspaces=true, breaklines=true,
    breakatwhitespace=true, breakindent=0pt, showstringspaces=false,
    extendedchars=false, literate={—}{{\textemdash}}1}}

\clearpage
\section{Case Study Details}
\label{app:case-study-details}

\subsection{Causal $PV$}
\label{app:causal-pv-implementation}

This case computes $O=PV$ from a matrix of attention weights $P$ and a matrix
of value vectors $V$. For one attention head, $P_{ij}$ is the weight that
query position $i$ assigns to position $j$, and $V_j$ is the value vector at
that position. Causal attention gives future positions zero weight, so
$P_{ij}=0$ for $j>i$. The output at position $i$ therefore depends only on
the first $i$ value vectors:
\[
O_i=\sum_{j=1}^{i}P_{ij}V_j.
\]
The reference computes $PV$ with dense batched matrix multiplication.

The Seed-Evolving submission uses the triangular structure of $P$ to skip
block multiplications. Its Triton kernel computes 64 output rows at a time.
For each group of rows, it reads $P$ in tiles of 64 rows by 128 columns and
multiplies each tile by the corresponding 128 rows of $V$. The kernel skips
tiles that lie entirely above the diagonal. For a tile that crosses the
diagonal, it sets the entries above the diagonal to zero when loading the tile.

\begin{figure}[htbp]
\centering
\includegraphics[width=\linewidth]{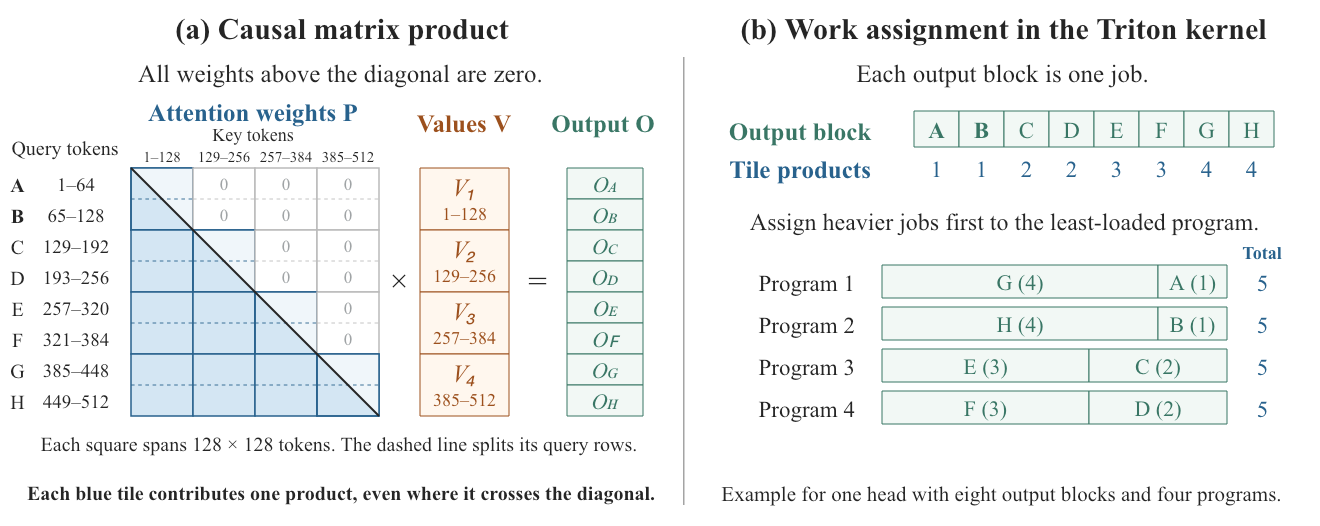}
\caption{Causal $PV$ for one attention head. (a) Each square spans 128 query
positions and 128 key positions. The dashed line divides it into two 64-row
tiles. Entries above the solid diagonal are zero. The kernel computes each
blue tile, including those that cross the diagonal. (b) Bar widths indicate the
number of tile products for each output block. In this example, pairing a
heavier block with a lighter one gives each of the four programs five tile
products.}
\label{fig:causal-pv-tiles}
\end{figure}

Output blocks near the beginning of the sequence require fewer tile products.
In Figure~\ref{fig:causal-pv-tiles}(a), blocks A and B each use only $V_1$,
while block C uses both $V_1$ and $V_2$. The candidate assigns the blocks
that require the most tile products first. For each block, it chooses the
Triton program with the fewest tile products assigned so far. It builds this schedule
on the CPU and reuses it on subsequent calls with the same shape. A single
Triton kernel then computes the assigned output blocks.

\FloatBarrier

\subsection{Projected RoPE Attention}
\label{app:projected-rope-implementation}

This case computes a causal attention module, including its input and output
projections. Given input activations $X$, the computation is
\[
\begin{aligned}
Z &= \operatorname{RMSNorm}(X),\\
Q &= ZW_Q^\top,\qquad K=ZW_K^\top,\qquad V=ZW_V^\top,\\
A &= \operatorname{CausalAttention}
     \bigl(\operatorname{RoPE}(Q),\operatorname{RoPE}(K),V\bigr),\\
Y_t &= \bigl[A_t^{(1)}\;A_t^{(2)}\;\cdots\;A_t^{(n_h)}\bigr]W_O^\top.
\end{aligned}
\]
Here, $W_Q,W_K,W_V$, and $W_O$ are projection weights. The projected vectors
are split into heads before attention, and RoPE encodes token positions by
rotating queries and keys. $A_t^{(h)}$ denotes the output for token $t$ from
head $h$, and $n_h$ is the number of heads. The brackets concatenate the head
outputs for the output projection. Batch indices are omitted. The case
returns $Y$, before the residual addition.

The candidate combines the QKV projections into one matrix multiplication and
uses FP8 for this multiplication and the output projection. It retains the
existing scaled dot-product attention implementation. Projection weights are
quantized during initialization. To quantize the activations, the candidate
needs scales for $Z$ and $A$. Rather than scanning each tensor separately to
determine its scale, it uses bounds derived from RMSNorm and attention.

\begin{figure}[htbp]
\centering
\includegraphics[width=\linewidth]{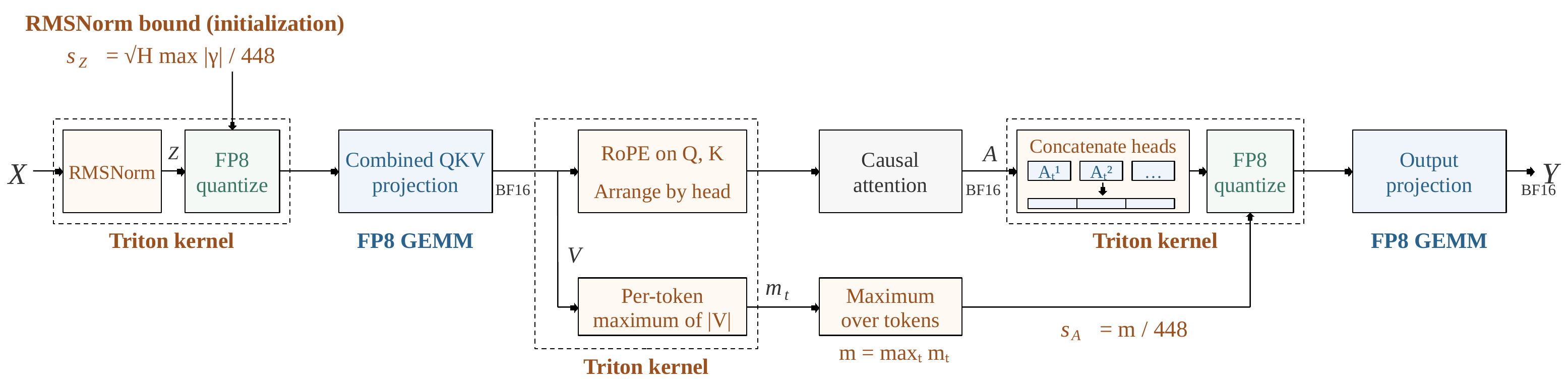}
\caption{Candidate computation for Projected RoPE attention. Dashed boxes
enclose fused Triton kernels. The lower branch collects one maximum $m_t$
per token from $V$, then reduces these values to determine the scale $s_A$
for quantizing $A$. The head concatenation schematic joins output vectors
for the same token. Projection weights are quantized to FP8 during
initialization.}
\label{fig:projected-rope-fp8}
\end{figure}

For the combined QKV projection, let $H$ denote the hidden dimension and
$\gamma$ the fixed RMSNorm weights. Each element of $Z$ satisfies
\[
|Z_{ij}|\leq \sqrt{H}\,\|\gamma\|_\infty.
\]
The candidate therefore sets
\[
s_Z=\frac{\sqrt{H}\,\|\gamma\|_\infty}{448},
\]
where $448$ is the largest finite magnitude in the FP8 format used here.
Since $H$ and $\gamma$ are fixed, this scale is computed during initialization.
At runtime, a Triton kernel fuses RMSNorm with FP8 conversion using $s_Z$.
The combined QKV projection consumes the quantized output.

For the output projection, the candidate uses the values supplied to attention.
Softmax produces nonnegative weights that sum to one, so each attention output
is a weighted average of value vectors. Across all heads,
\[
\max|A|\leq \max|V|.
\]
The candidate collects the maximum absolute value of $V$ for each token while
arranging the vectors by head. The same Triton kernel applies RoPE to $Q$ and
$K$ and computes
\[
m_t=\max_{h,d}|V_{t,h,d}|,
\]
where $h$ indexes heads and $d$ indexes components within each head. A separate
kernel reduces these values and sets
\[
s_A=\frac{\max_t m_t}{448}.
\]
After attention, another Triton kernel concatenates the head outputs and
converts them to FP8 using $s_A$. This avoids a separate scan of $A$ to determine
its scale. Figure~\ref{fig:projected-rope-fp8} shows the computation and kernel
boundaries.

The candidate also uses CUDA Graph replay to reduce launch overhead. Our
\textbf{Further optimized} variant processes multiple heads in parallel in the
RoPE kernel and applies low-rank approximation to selected QKV projections.
Each approximated projection is replaced with two smaller matrix
multiplications. Both the candidate and the further optimized variant pass
the quality checks on all three depth inputs.

\subsection{Stable Diffusion}
\label{app:stable-diffusion-implementation}

Stable Diffusion starts with random noise in a compressed image representation,
called a latent. At each denoising step, the UNet predicts noise in the current
latent, guided by an encoded text prompt. The sampler uses this prediction to
update the latent. After the final step, a decoder converts the latent into
an image. Each step requires a UNet evaluation, so the sampling scheme affects
the cost of generation.

PNDM and DPM-Solver++ use different numerical rules to update the latent from
the predicted noise. The candidate replaces the reference's 50-step PNDM
schedule with 20 steps of second-order multistep DPM-Solver++, using a Karras
noise schedule.

\begin{figure}[htbp]
\centering
\includegraphics[width=\linewidth]{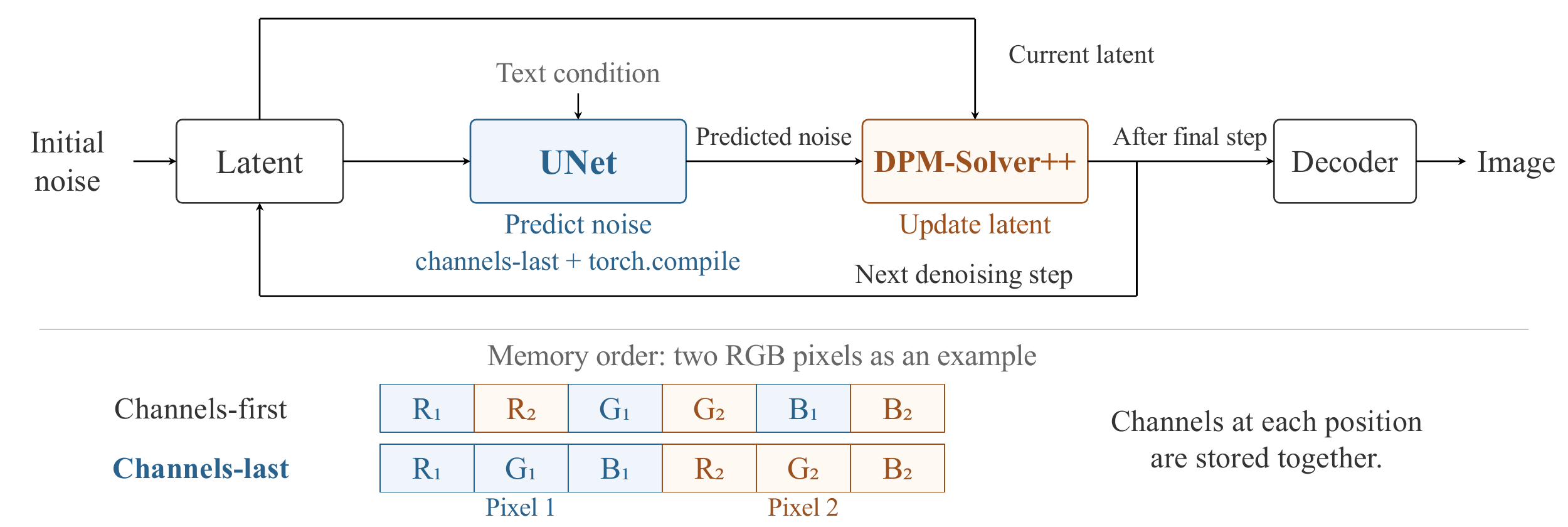}
\caption{The Stable Diffusion solution from Seed-Evolving under the full KACoBench setting.
The latent is a compressed image representation, and the text condition encodes
the input prompt. DPM-Solver++ uses the UNet's noise prediction to update the
latent at each denoising step. The memory example illustrates channels-last
storage: channel values at the same spatial position are stored together.}
\label{fig:stable-diffusion-sampling}
\end{figure}

For UNet execution, the candidate uses \texttt{torch.compile} in its default
mode, a channels-last memory layout, and cuDNN autotuning. Channels-last stores the channel values
at each spatial position contiguously.
Figure~\ref{fig:stable-diffusion-sampling} illustrates the sampling change and
memory layout.

Our \textbf{Further optimized} variant retains the sampling scheme but compiles
the UNet in max-autotune mode. It uses the default memory layout instead of
channels-last and disables cuDNN autotuning.

\end{document}